\documentclass[conference]{IEEEtran}
\usepackage[T1]{fontenc}
\usepackage{mathptmx}
\usepackage{amsmath,amssymb,graphicx,booktabs,xcolor,url,tabularx}
\usepackage[hidelinks]{hyperref}
\usepackage{placeins}
\graphicspath{{figures/}}
\newcommand{\R}{\mathbb{R}}
\title{Roadside-Aided Drift Correction for Streaming Visual Reconstruction}
\author{\IEEEauthorblockN{Feng Huang$^{1}$, Qijun Qin$^{1}$, Wei Hu$^{2}$, Kevin Chen$^{2}$, Mengmeng Yang$^{3}$, Weisong Wen$^{1,*}$}
\IEEEauthorblockA{$^{1}$Department of Aeronautical and Aviation Engineering, The Hong Kong Polytechnic University, Hong Kong SAR, China}
\IEEEauthorblockA{$^{2}$Hong Kong Applied Science and Technology Research Institute (ASTRI), Hong Kong}
\IEEEauthorblockA{$^{3}$Tsinghua University, Beijing, China}
\IEEEauthorblockA{$^{*}$Corresponding author}}
\makeatletter
\newcommand{\overviewcaption}[1]{\begingroup\def\@captype{figure}\caption{#1}\endgroup}
\makeatother
\makeatletter
\g@addto@macro\@maketitle{\begin{minipage}{\textwidth}\centering
\includegraphics[width=\textwidth]{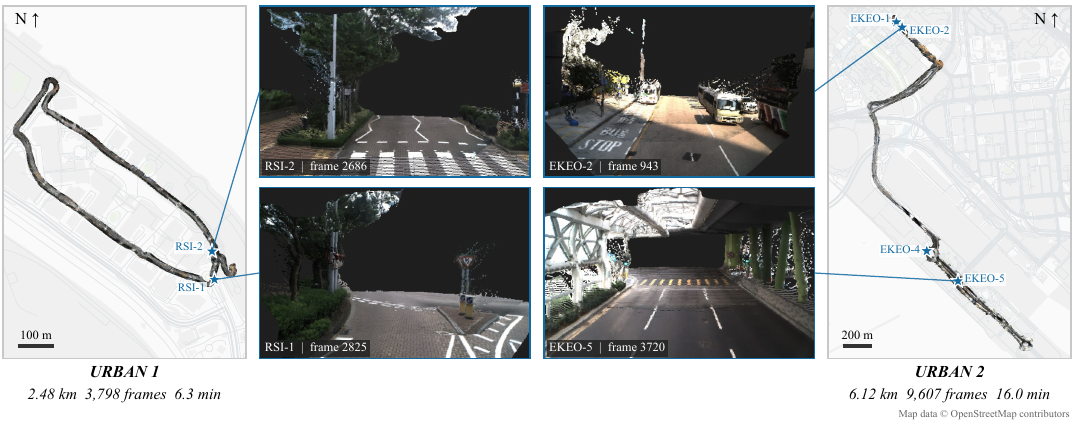}
\setcounter{figure}{0}\overviewcaption{Reconstruction by our method. The local point maps of Urban 1 (left) and Urban 2 (right) are shown over a street map, with close-ups near two stations per site (middle). Stars mark the roadside stations. Map data \copyright\ \href{https://www.openstreetmap.org/copyright}{OpenStreetMap contributors}.\label{fig:overview}}
\end{minipage}\vspace{0.5em}}
\makeatother
\begin{document}
\maketitle
\setcounter{figure}{1}
\begin{abstract}
Real-time streaming 3D reconstruction recovers locally consistent geometry from vehicle-mounted video, but over long urban drives its scale and heading errors accumulate. The map then drifts far from its true geographic position, and dense traffic, occlusions, and repetitive facades aggravate the drift. Roadside sensors observe vehicles in a fixed geographic frame, yet they are rarely used to aid streaming reconstruction. This paper investigates whether roadside LiDAR observations can correct this drift. Vehicle-position anchors from calibrated roadside LiDAR tracks are fused with consumer GNSS fixes and the relative motion of the streaming reconstruction in a reduced position--yaw--scale factor graph. The optimized poses and scales place the local point maps in a common geographic frame. On two long sequences in dense urban areas, the roadside-aided method reduces the 3D RMSE of the raw streaming reconstruction from 119.15 m and 379.48 m to 8.18 m and 11.81 m. It achieves the lowest error among all compared methods on the longer recording and among the methods with full-route output on the shorter one. Within 50 m of a roadside station, the roadside anchors reduce the remaining error by 74\% and 60\%. Our implementation will be publicly released at \url{https://github.com/DarrenWong/rsi_recon}.
\end{abstract}

\section{Introduction}
Learned reconstruction models now estimate camera motion and dense geometry directly from images~\cite{wang2024dust3r,leroy2024mast3r,wang2025vggt,wang2025cut3r}. Streaming versions process video frame by frame, which suits mapping from a moving vehicle. A usable road map also requires correct geographic placement, since a small heading error early in a drive shifts everything recorded after it by hundreds of meters over a few kilometers. Moving vehicles and fast-changing urban scenes weaken the frame-to-frame cues that a streaming model depends on, and consumer GNSS, which can bound the drift, suffers from multipath and non-line-of-sight reception in dense urban areas~\cite{obst2012multipath,hsu2023urbannav}.

Roadside sensors observe passing vehicles in a fixed, surveyed frame that does not depend on the vehicle's own trajectory estimate. In vehicle--infrastructure cooperation, they mostly serve perception, extending the field of view for detection and tracking~\cite{wan2026cpreview,bang2026clife} and, recently, appearance-oriented scene reconstruction~\cite{jagtap2025v2xgaussians}. Infrastructure measurements have also been fused with vehicle odometry in factor graphs~\cite{gulati2016vehicle}, used to correct visual maps~\cite{cui2024vilam}, and used for cooperative localization~\cite{jiang2023roadside,jiang2024accurate}. This paper uses roadside observations as absolute position anchors to correct the drift of a streaming reconstruction backbone in dense urban areas and analyzes where along the route these anchors are most effective.

We build on an existing streaming visual reconstruction backbone~\cite{han2026abot} and introduce roadside LiDAR constraints for drift correction without modifying the backbone (Fig.~\ref{fig:framework}). Our main contributions are as follows.
\begin{enumerate}
\item We propose a roadside-aided drift correction framework that aligns streaming 3D reconstruction with a geographic reference frame. The framework integrates the backbone's relative motion, consumer GNSS measurements, and roadside LiDAR position anchors through a reduced position--yaw--scale factor graph.

\item We introduce an anchor construction and robust weighting scheme to incorporate roadside LiDAR tracks into the factor graph. The scheme identifies the ego-vehicle track using consumer GNSS alone and weights the anchors from each roadside pass according to their agreement with held-out GNSS fixes.

\item We evaluate the proposed framework on two long urban sequences against reconstruction and localization baselines. Our method achieves the lowest error among methods with full-route output, with the largest gains near roadside stations.
\end{enumerate}

\section{Related Work}
\subsection{Learned Reconstruction and SLAM}
DUSt3R~\cite{wang2024dust3r} and MASt3R~\cite{leroy2024mast3r} regress pointmaps from image pairs, and VGGT~\cite{wang2025vggt} predicts cameras and geometry for many views in one forward pass. Streaming variants such as CUT3R update a recurrent state with every frame~\cite{wang2025cut3r}. ABot-Recon~\cite{han2026abot}, which we build on, predicts a local point map and the relative pose to the previous frame from a fixed window of recent frames. These models are usually evaluated on local or short-sequence geometry, and on-board validation is rarely reported~\cite{liao2026reconsurvey}, so their geographic placement over kilometer-scale drives has received little attention. MASt3R-SLAM~\cite{murai2025mast3rslam} builds a dense SLAM system on such priors. Classical monocular visual odometry for intelligent vehicles drifts as well and has been corrected with learned drift models~\cite{wagih2022driftreduction}; we address the same problem with external anchors.

\subsection{GNSS-Aided Visual Localization}
Tightly coupling GNSS with visual odometry bounds long-term drift in vehicle localization~\cite{schreiber2016vehicle}. GVINS fuses raw GNSS, visual, and inertial measurements in a single estimator~\cite{cao2022gvins}, and GICI-LIB provides a general GNSS/INS/camera integration library~\cite{chi2023gici}. In urban canyons, multipath and non-line-of-sight errors have been handled with 3D-map-based exclusion~\cite{obst2012multipath} and with robust optimization that down-weights inconsistent measurements~\cite{sunderhauf2012multipath}, which our per-pass anchor weighting follows. Urban datasets such as UrbanNav document these conditions~\cite{hsu2023urbannav}.

\subsection{Infrastructure-Assisted Perception, Mapping, and Localization}
Vehicle--infrastructure datasets~\cite{yu2022dairv2x,yu2023v2xseq,zimmer2024tumtraf,qin2025urbanv2x,vosshans2025coopscenes} mainly target cooperative perception and forecasting, where pose errors between agents are a nuisance in feature or object fusion~\cite{wan2026cpreview}, and roadside camera--LiDAR systems now track road users on edge hardware~\cite{bang2026clife}. Roadside units have also built intersection HD maps~\cite{chen2025rsseq}, and V2X-Gaussians adds roadside views to dynamic Gaussian splatting~\cite{jagtap2025v2xgaussians}. These works use the roadside to see more of the scene, whereas we use it to fix where the vehicle's own reconstruction lies. Gulati et al.~\cite{gulati2016vehicle} fuse infrastructure observations of the vehicle in a factor graph, VILAM~\cite{cui2024vilam} corrects a vehicle's visual map with roadside geometry through a graph, and vehicles have been localized with LiDAR-equipped infrastructure~\cite{jiang2023roadside,jiang2024accurate,ufil2026}. Roadside infrastructure has also assisted LiDAR/inertial mapping~\cite{huang2023roadsidemapping} and, through roadside GNSS, vehicle positioning~\cite{huang2025roadsidegnss}.

\section{Methodology}
\begin{figure*}[t]
\centering\includegraphics[width=\textwidth]{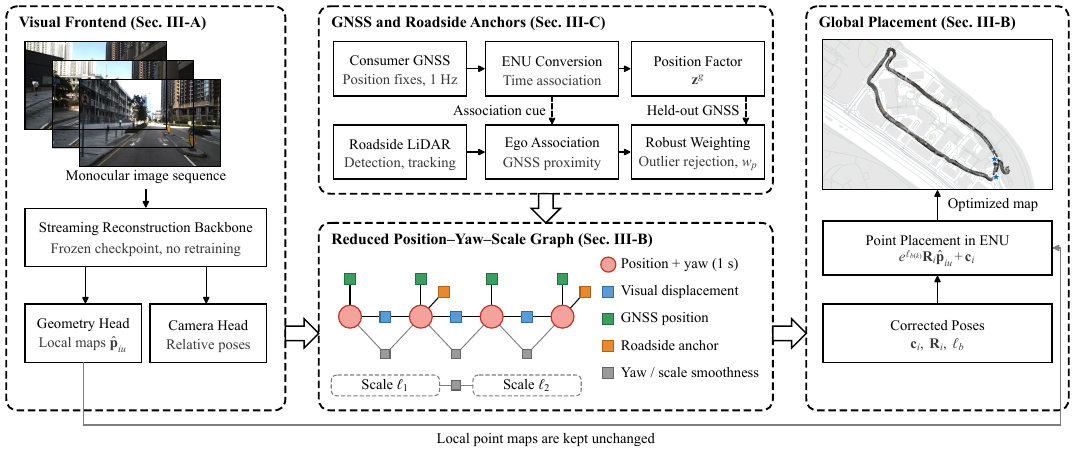}
\caption{System overview. The reduced graph fuses the backbone's relative poses with GNSS and weighted roadside anchors to place its local point maps in a georeferenced map.}
\label{fig:framework}
\end{figure*}
As shown in Fig.~\ref{fig:framework}, the streaming backbone provides relative camera motion and local point maps (Sec.~\ref{sec:measurements}). A reduced position--yaw--scale graph fuses this visual motion with GNSS and roadside anchors to place the local point maps in a geographic frame (Sec.~\ref{sec:graph}, Fig.~\ref{fig:overview}). The anchors are built from roadside LiDAR tracks of the ego vehicle through GNSS-based association and robust per-pass weighting (Sec.~\ref{sec:anchors}).
\subsection{Problem Formulation}\label{sec:measurements}
For image $i$, the camera head of the backbone provides the camera center $\hat{\mathbf c}_i$ and rotation $\hat{\mathbf R}_i$, and its geometry head provides the local point map $\hat{\mathbf p}_{iu}$, all in the backbone's own drifting frame. Consumer GNSS fixes $\mathbf z^g_j$ and calibrated roadside anchors $\mathbf z^a_a$ are expressed in a local east--north--up (ENU) frame. The goal is to estimate the camera centers $\mathbf c_i$ and rotations $\mathbf R_i$ in ENU, together with the backbone's metric scale, so that every local point map can be placed in the same geographic frame. A SPAN-CPT GNSS-RTK/INS (GNSS/INS) supplies the evaluation reference and the camera lever arm, but it is never used as a measurement in the fusion.

\subsection{Reduced Position--Yaw--Scale Graph}\label{sec:graph}
Graph nodes are placed at 1-s intervals, and node $k$ holds a position $\mathbf x_k\in\R^3$, a yaw correction $\psi_k$, and a log-scale $\ell_{b(k)}$ shared by all nodes in the same 30-s block. Let $f(k)$ be the first frame assigned to node $k$, and let $\mathbf R_{g,k}$ be a fixed rotation that aligns the visual up direction with the ENU vertical. The corrected camera center is
\begin{equation}
 \mathbf c_i=\mathbf x_k+e^{\ell_{b(k)}}\mathbf R_z(\psi_k)\mathbf R_{g,k}
 (\hat{\mathbf c}_i-\hat{\mathbf c}_{f(k)}),
\end{equation}
and the corrected orientation is $\mathbf R_i=\mathbf R_z(\psi_k)\mathbf R_{g,k}\hat{\mathbf R}_i$. The state is smaller than a per-node Sim(3), because roll and pitch come from the backbone and scale changes only between 30-s blocks.

The objective sums relative-motion, smoothness, GNSS, and anchor terms:
\begin{align}
 E={}&\sum_k\|\mathbf r^v_k\|^2_{\Sigma_v^{-1}}
 +\sum_k\frac{(\psi_{k+1}-\psi_k)^2}{\sigma_\psi^2}\nonumber\\
 &+\sum_b\frac{(\ell_{b+1}-\ell_b)^2}{\sigma_\ell^2}
 +\sum_j\|\mathbf c_{i_j}-\mathbf z^g_j\|^2_{\Sigma_g^{-1}}\nonumber\\
 &
 +\sum_a w_{p(a)}\|\mathbf c_{i_a}-\mathbf z^a_a\|^2_{\Sigma_a^{-1}}
,
\end{align}
where $\mathbf r^v_k$ is the difference between the optimized node displacement and the scaled, rotated backbone displacement. We use $\sigma_\psi=0.5^\circ$ per node transition and $\sigma_\ell=0.003$, a visual displacement standard deviation of 0.1 m, GNSS standard deviations of $(5,5,10)$ m, and roadside standard deviations of $(1.5,1.5,3)$ m before per-pass weighting.

Each local point is placed at $e^{\ell_{b(k)}}\mathbf R_i\hat{\mathbf p}_{iu}+\mathbf c_i$.

\subsection{Anchor Construction and Robust Weighting}\label{sec:anchors}
The anchor pipeline handles each roadside pass separately. Within a pass, car and large-vehicle tracks with at least eight detections are ranked by their median horizontal distance to the consumer GNSS fixes at matching times. The closest track is accepted if this distance is at most 10~m, and other moving tracks within 5~m of it are also kept, since the tracker sometimes splits one vehicle into several IDs. The tracked box center is taken as the horizontal camera position. The anchor height is the estimated road height plus a fixed camera height, which we calibrated offline from onboard LiDAR ground returns and the sensor extrinsics.

Since a calibration offset or a wrong association can bias the solution, each pass $p$ is weighted by how well it agrees with GNSS fixes the solver has not seen. We withhold several nearby 30-s windows of GNSS fixes, together with pass $p$ itself, and predict the withheld fixes. The per-axis second moment of these prediction residuals gives an empirical uncertainty $v_{p,d}$. With $r_{p,d}$ the median residual of the withheld anchors of pass $p$ along the east and north axes $d\in\{x,y\}$, and $\sigma_a=1.5$~m the horizontal anchor standard deviation,
\begin{equation}
 d_p^2=\sum_{d\in\{x,y\}}\frac{r_{p,d}^2}{v_{p,d}+\sigma_a^2},\label{eq:dp}
\end{equation}
\begin{equation}
 w_p=\begin{cases}(1+d_p^2/2.3849^2)^{-1},&d_p^2\leq11.62,\\0,&\text{otherwise},\end{cases}\label{eq:wp}
\end{equation}
which is a Cauchy weight with tuning constant 2.3849 and a gate at the 99.7\% quantile of $\chi^2_2$. The graph is solved offline over each recording.

\section{Experiments}
\subsection{Sensor Setup and Datasets}
\begin{figure}[t]
\centering\includegraphics[width=\columnwidth]{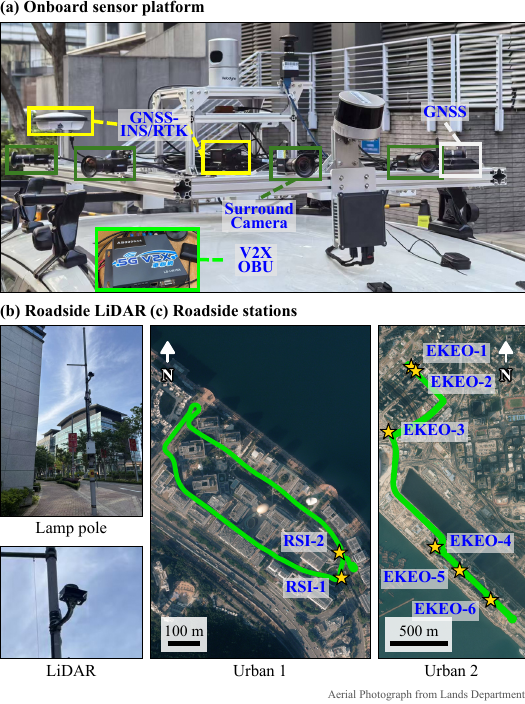}
\caption{Sensor platform. (a) Onboard rack. (b) Roadside LiDAR on a lamp pole. (c) Roadside stations and reference trajectories (green) of Urban 1 (left) and Urban 2 (right).}
\label{fig:sensors}
\end{figure}
\begin{table}[t]
\centering
\caption{Sensors used in this study.}
\label{tab:sensors}
\footnotesize
\setlength{\tabcolsep}{3pt}
\begin{tabularx}{\columnwidth}{@{}l>{\raggedright\arraybackslash}Xll@{}}
\toprule
Platform & Sensor & Rate & Use\\
\midrule
Vehicle & Hikvision MV-CS050-10GC PRO (front camera) & 10 Hz & Backbone input\\
 & u-blox GNSS receiver & 1 Hz & $\mathbf z^g$, association\\
 & NovAtel SPAN-CPT GNSS-RTK/INS & 100 Hz & Reference only\\
\midrule
Urban 1 & 2$\times$ Innovusion Jaguar LiDAR & 10 Hz & Anchors\\
Urban 2 & Seyond / RoboSense LiDAR & 10 Hz & Anchors\\
\bottomrule
\end{tabularx}
\end{table}
The test vehicle (Fig.~\ref{fig:sensors}, Table~\ref{tab:sensors}) carries a seven-camera Hikvision rig ($2200\times1740$ pixels), of which we use the front camera. Its images are undistorted, downsampled by two, and cropped to $1100\times595$ pixels. The post-processed SPAN-CPT solution provides the reference trajectory and the camera lever arm, and vehicle and roadside clocks are synchronized to GPS time via PTP.

The roadside LiDARs are mounted on operational lamp poles. The six Urban 2 stations carry Seyond (EKEO-1, -2, -4, -6) or RoboSense (EKEO-3, -5) LiDARs. The route passes EKEO-1, -2, -4, -5, and -6 and never comes closer than about 36~m to EKEO-3. At the Urban 1 C-V2X testbed, one pole carries two Innovusion Jaguar LiDARs (RSI-1 and RSI-2). The site calibrations give each scan in the site ENU frame.

Urban 1 is a small loop on the C-V2X testbed with 3798 frames (about 380 s and 2.48 km) that passes its two roadside stations twice each, giving four passes. Urban 2 is a longer and more complex drive of 9607 frames (about 961 s and 6.12 km) with sparser roadside coverage and five passes.

\subsection{Baselines and Metrics}
\textbf{ABot-Recon baselines:} The backbone in all experiments is ABot-Recon~\cite{han2026abot}, used without retraining. We compare its raw output, the reduced graph with GNSS only (ABot-Recon + GNSS, referred to as the GNSS-only graph), and Ours, which adds the roadside anchors. The comparison between the last two isolates the contribution of the roadside anchors.

\textbf{Learned windowed reconstruction:} We evaluate VGGT-$\Omega$~\cite{wang2026vggtomega} with the official 512 checkpoint and balanced preprocessing on every fifth frame plus the final one (761 inputs for Urban 1, 1923 for Urban 2). Independent windows of up to 440 frames with 110-frame overlap (two for Urban 1, six for Urban 2) are inferred on one NVIDIA RTX 6000 Ada GPU. They are stitched with our own robust overlap Sim(3) registration.

\textbf{GNSS--visual--inertial systems:} GVINS~\cite{cao2022gvins} and GICI-LIB~\cite{chi2023gici} use the same front-camera images, the onboard IMU, and the raw observations of the same GNSS receiver, and GICI-LIB runs in its SPP/IMU/camera mode. On the Urban 2 recording, we lowered the GVINS initialization threshold from 10 to 6 valid satellites and widened the GICI-LIB initialization yaw gate from $0.5^\circ$ to $1^\circ$.

\textbf{Learned SLAM:} We evaluate MASt3R-SLAM~\cite{murai2025mast3rslam} on the same calibrated front-camera images. Errors are evaluated at 212 and 637 optimized keyframe timestamps for Urban 1 and Urban 2, and coverage is the fraction of input frames logged in the tracking state, excluding initialization and relocalization.

\textbf{Infrastructure-assisted mapping:} We reimplement VILAM~\cite{cui2024vilam} from its paper, as no code is public. Its local map is VINS-Mono~\cite{qin2018vins} without loop closure on the same images and IMU. Roadside measurements come from 5-s LiDAR windows with 0.5-m occupancy voxels and tangent planes, each 30-m map segment is elastically registered to the nearest roadside planes, and the corrected poses enter our graph backend as pose factors. As in the original, GNSS gives only the initial localization and is not optimized. VINS-Mono restarts four times on Urban 2, and each session is processed independently.

We report the 3D root-mean-square position error, i.e., absolute trajectory error (ATE), and the mean per-timestamp horizontal error ($H_{\rm mean}$), over the full recordings where output is available and the reported valid subsets otherwise. Raw ABot-Recon, the stitched VGGT-$\Omega$ trajectory, MASt3R-SLAM, and VILAM use GNSS at most for initialization, so each is aligned to the GNSS/INS reference with one similarity fit over its first 100~m and then scored over the whole route. The methods that use GNSS are scored directly in ENU without any alignment.

We also score the placed dense map for the three ABot-Recon variants. The local points within 30~m of the camera are placed with each variant's poses and scales and voxelized at 0.2~m. The reference is a LiDAR map of each site, registered to the site ENU frame against the onboard LiDAR scans placed with GNSS/INS and cropped to a 30-m corridor around the reference trajectory. We report accuracy (mean distance from the reconstruction to the reference), completeness (mean distance from the reference to the reconstruction), their mean (Chamfer distance), and the F1 score at 1~m over the whole route. The clouds are scored as placed, without any alignment to the reference map.

\begin{figure*}[!t]
\centering\includegraphics[width=\textwidth]{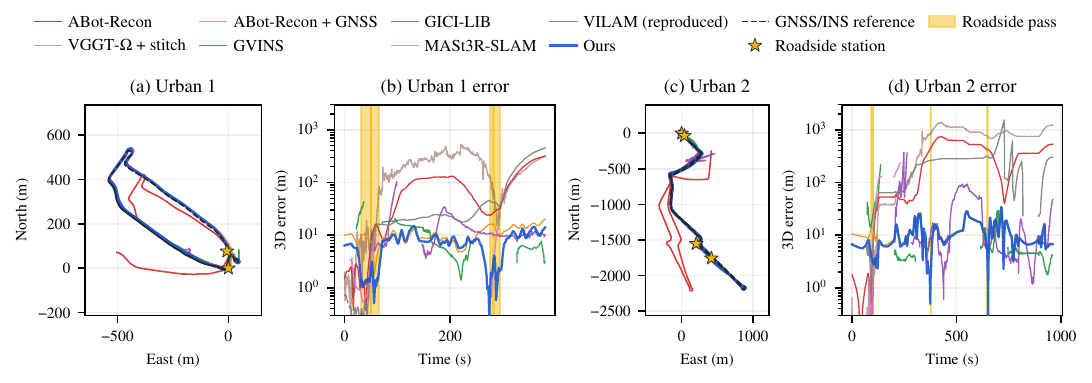}
\caption{Full-recording comparison for Urban 1 (a,b) and Urban 2 (c,d). Panels (a,c) show the trajectories and (b,d) the per-frame 3D error on a log scale. Gaps mark timestamps without output, and stars and shaded bands mark the anchor stations and accepted passes. VGGT-$\Omega$ and VILAM appear only as error curves.}
\label{fig:full_sequence_trajectory}
\end{figure*}

\subsection{Comparison with Baselines}
\begin{table}[t]
\centering\caption{Trajectory comparison. ATE: 3D RMSE (m). $H_{\rm mean}$: mean horizontal error (m). Cov.: valid-output coverage (\%). $\dagger$: errors on optimized keyframes. $\star$: errors on sampled frames with our window stitching. $\ddagger$: our reproduction. Bold: best among the methods with full-route output. Red: coverage below 80\% due to tracking loss or failed initialization.}
\label{tab:main}\small
\setlength{\tabcolsep}{3pt}
\begin{tabularx}{\columnwidth}{@{}lXrrr@{}}\toprule
Site & Method & ATE & $H_{\rm mean}$ & Cov.\\\midrule
Urban 1 & ABot-Recon & 119.15 & 86.31 & \textbf{100.00}\\
 & VGGT-$\Omega$ + stitch$^\star$ & 234.49 & 192.34 & 20.04\\
 & ABot-Recon + GNSS & 10.99 & 8.18 & \textbf{100.00}\\
 & GVINS & 12.72 & 6.63 & \textcolor{red}{61.90}\\
 & GICI-LIB & 18.99 & 9.42 & \textcolor{red}{72.99}\\
 & MASt3R-SLAM$^\dagger$ & 5.28 & 3.96 & \textcolor{red}{18.48}\\
 & VILAM (reproduced)$^\ddagger$ & 136.81 & 71.40 & 98.71\\
 & \textbf{Ours} & \textbf{8.18} & \textbf{7.00} & \textbf{100.00}\\
\midrule
Urban 2 & ABot-Recon & 379.48 & 293.70 & \textbf{100.00}\\
 & VGGT-$\Omega$ + stitch$^\star$ & 768.76 & 628.84 & 20.02\\
 & ABot-Recon + GNSS & 12.48 & 9.43 & \textbf{100.00}\\
 & GVINS & 23.58 & 9.56 & \textcolor{red}{47.99}\\
 & GICI-LIB & 49.10 & 25.77 & \textcolor{red}{76.38}\\
 & MASt3R-SLAM$^\dagger$ & 126.42 & 98.79 & \textcolor{red}{23.98}\\
 & VILAM (reproduced)$^\ddagger$ & 295.42 & 183.69 & 85.13\\
 & \textbf{Ours} & \textbf{11.81} & \textbf{9.04} & \textbf{100.00}\\
\bottomrule
\end{tabularx}
\end{table}
As Table~\ref{tab:main} and Fig.~\ref{fig:full_sequence_trajectory} show, Ours has the lowest ATE at both sites among the methods that output a trajectory for the full route, with 8.18 m at Urban 1 and 11.81 m at Urban 2. The methods with a lower error at Urban 1 cover only part of the route.

The stitched VGGT-$\Omega$ baseline outputs all sampled timestamps, and Ours obtains 8.19 m and 11.81 m ATE on the same timestamps.
GVINS and GICI-LIB cover only 48--76\% of the timestamps, with ATE of 12.72--49.10 m over them. GVINS reaches 6.63 m mean horizontal error at Urban 1 over 61.90\% coverage, compared with 7.00 m for Ours over the full route.

MASt3R-SLAM logs only 702 of 3798 Urban 1 frames (18.48\%) and 2304 of 9607 Urban 2 frames (23.98\%) in the tracking state. Urban 1 tracking is concentrated in the first 58 s and at 278--291 s, and the last Urban 2 keyframe is at about 230 s of the 961-s recording. On the same keyframe timestamps, Ours achieves 2.79 m and 8.28 m ATE.

In our VILAM reproduction, the horizontal error at arrival often exceeds the capture range of nearest-plane association, and the road-dominated overlap constrains height and tilt but not horizontal position. Without GNSS factors, the VINS-Mono drift between stations is also not bounded.

\subsection{Analysis of the Roadside Anchors}
The GNSS-only graph and Ours differ only in the roadside anchors. At Urban 1, adding the roadside anchors reduces ATE from 10.99 m to 8.18 m (25.6\%), and at Urban 2 it reduces ATE from 12.48 m to 11.81 m (5.4\%). Mean horizontal error drops from 8.18 m to 7.00 m and from 9.43 m to 9.04 m, respectively.

The anchors mainly correct height, the axis that consumer GNSS constrains least. Vertical RMSE falls from 6.92 m to 2.54 m (63\%) at Urban 1 and from 5.61 m to 4.33 m (23\%) at Urban 2. Horizontal RMSE changes from 8.53 m to 7.77 m and from 11.15 m to 10.99 m. GNSS weakly constrains height ($\sigma=10$ m), whereas each anchor ties the camera height to the road surface ($\sigma=3$ m), and slowly varying height errors let this correction persist between stations.

\begin{table}[t]
\centering\caption{Accuracy of the placed dense map against the LiDAR reference map. Acc., Comp., Chamfer: mean distances (m). F1: F1 score at 1~m. Best per site in bold.}
\label{tab:map}\small
\setlength{\tabcolsep}{3pt}
\begin{tabularx}{\columnwidth}{@{}lXrrrr@{}}\toprule
Site & Method & Acc. & Comp. & Chamfer & F1\\\midrule
Urban 1 & ABot-Recon & 20.88 & 20.21 & 20.54 & 0.066\\
 & ABot-Recon + GNSS & 3.13 & 3.49 & 3.31 & 0.261\\
 & \textbf{Ours} & \textbf{1.63} & \textbf{2.50} & \textbf{2.07} & \textbf{0.436}\\
\midrule
Urban 2 & ABot-Recon & 55.26 & 38.52 & 46.89 & 0.001\\
 & ABot-Recon + GNSS & 3.51 & 3.25 & 3.38 & 0.211\\
 & \textbf{Ours} & \textbf{2.86} & \textbf{2.72} & \textbf{2.79} & \textbf{0.311}\\
\bottomrule
\end{tabularx}
\end{table}
The placed dense maps show the same ordering (Table~\ref{tab:map}). The raw reconstruction, placed with one global similarity fit, lies tens of meters from the reference map and hardly overlaps it at 1~m. The GNSS-only graph brings the Chamfer distance to 3.31~m at Urban 1 and 3.38~m at Urban 2, and the roadside anchors reduce it further to 2.07~m and 2.79~m (37.6\% and 17.6\%). The F1 score at 1~m rises from 0.261 to 0.436 and from 0.211 to 0.311. The relative gain of the map is larger than that of the trajectory, which is consistent with the height correction, since a height offset displaces the whole reconstructed road surface from the reference.

\begin{figure}[t]
\centering\includegraphics[width=\columnwidth]{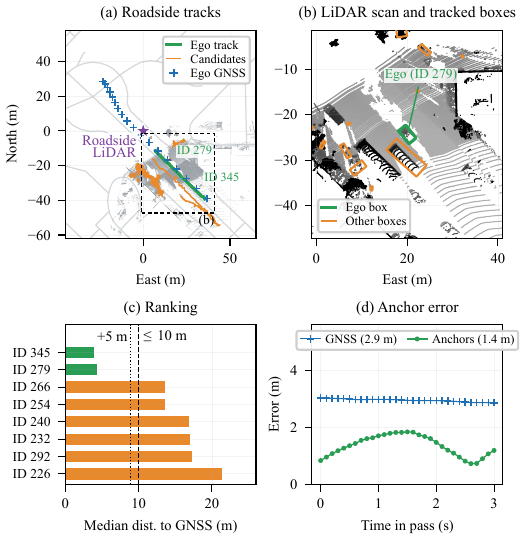}
\caption{Ego association on an Urban 2 pass at EKEO-1. (a) Roadside tracks and GNSS fixes (the star marks the LiDAR). (b) Zoom of the dashed region with the tracked boxes. (c) Median track-to-GNSS distance with the 10-m (dashed) and 5-m (dotted) thresholds. (d) Horizontal error of the anchors and of the GNSS fixes.}
\label{fig:association}
\end{figure}
Fig.~\ref{fig:association} illustrates the anchor construction on one Urban 2 pass at EKEO-1. Two tracker IDs lie about 4~m from the GNSS fixes and are kept as fragments of the ego track, whereas every other candidate is more than 13~m away and is discarded by the 10-m gate. The resulting anchors have a median horizontal error of 1.4~m with respect to GNSS/INS, against 2.9~m for the GNSS fixes over the same pass.

\begin{table}[t]
\centering\caption{Roadside passes in temporal order. $n$: anchors in the pass. $d_p^2$, $w_p$: Eqs.~(\ref{eq:dp})--(\ref{eq:wp}). Err.: median horizontal anchor error vs.\ GNSS/INS. $\dagger$: rejected by the gate.}
\label{tab:passes}\small
\setlength{\tabcolsep}{4pt}
\begin{tabular}{@{}llrrrr@{}}\toprule
Site & Station & $n$ & $d_p^2$ & $w_p$ & Err. (m)\\\midrule
Urban 1 & RSI-2 & 192 & 0.89 & 0.86 & 0.38\\
 & RSI-1 & 140 & 1.32 & 0.81 & 0.92\\
 & RSI-2 & 64 & 0.16 & 0.97 & 1.05\\
 & RSI-1 & 125 & 0.35 & 0.94 & 0.92\\
\midrule
Urban 2 & EKEO-1 & 31 & 0.41 & 0.93 & 1.35\\
 & EKEO-2 & 25 & 0.47 & 0.92 & 1.61\\
 & EKEO-5 & 22 & 0.61 & 0.90 & 1.37\\
 & EKEO-6$^\dagger$ & 35 & 13.65 & 0.00 & 25.29\\
 & EKEO-4 & 42 & 0.42 & 0.93 & 1.31\\
\bottomrule
\end{tabular}
\end{table}
As listed in Table~\ref{tab:passes}, the median horizontal anchor error of the accepted passes is 0.38--1.05 m at Urban 1 and 1.31--1.61 m at Urban 2 with respect to GNSS/INS. This is consistent with the 1.5-m horizontal standard deviation assumed in the graph. All accepted passes receive weights between 0.81 and 0.97. The EKEO-6 pass has a median anchor error of 25.29 m, and its statistic $d_p^2=13.65$ exceeds the gate of 11.62, so it receives zero weight.

\begin{table}[t]
\centering\caption{3D RMSE (m) by along-track distance to the nearest accepted anchor. Share: fraction of frames. $\Delta$: relative change.}
\label{tab:distance}\small
\setlength{\tabcolsep}{4pt}
\begin{tabular}{@{}llrrrr@{}}\toprule
Site & Distance & Share & GNSS-only & Ours & $\Delta$\\\midrule
Urban 1 & 0--50 m & 22.4\% & 10.34 & 2.72 & $-73.7\%$\\
 & 50--200 m & 19.5\% & 11.34 & 7.68 & $-32.3\%$\\
 & 200--500 m & 27.8\% & 11.28 & 9.82 & $-12.9\%$\\
 & $>$500 m & 30.3\% & 10.96 & 9.42 & $-14.1\%$\\
\midrule
Urban 2 & 0--50 m & 5.2\% & 11.51 & 4.62 & $-59.9\%$\\
 & 50--200 m & 14.9\% & 10.60 & 8.05 & $-24.0\%$\\
 & 200--500 m & 26.6\% & 14.62 & 14.59 & $-0.2\%$\\
 & $>$500 m & 53.4\% & 11.89 & 11.63 & $-2.2\%$\\
\bottomrule
\end{tabular}
\end{table}
Table~\ref{tab:distance} groups the frames by their along-track distance to the nearest accepted anchor. Near the stations the anchors give the largest gain. Within 50 m, the 3D RMSE falls by 73.7\% at Urban 1 and 59.9\% at Urban 2, to 2.72 m and 4.62 m, and by 32.3\% and 24.0\% at 50--200 m. Farther away the gain depends on station coverage. It remains 12.9--14.1\% beyond 200 m at Urban 1, where 30.3\% of the frames lie more than 500 m from an accepted anchor, but only 0.2--2.2\% at Urban 2, where this share is 53.4\%. Coverage thus explains much of the difference between the 25.6\% and 5.4\% full-route gains.

The block scale factor $e^{\ell_b}$ estimated by Ours varies along both routes, and the GNSS-only graph recovers nearly the same variation. A similarity fit over the first 100~m cannot represent this scale drift, which is one reason the raw backbone reaches 119.15 m and 379.48 m ATE.

\section{Conclusion and Future Work}
This paper presented a roadside-aided drift correction for a streaming reconstruction backbone. Roadside LiDAR tracks of the ego vehicle are associated through consumer GNSS and weighted per pass by held-out GNSS residuals. Together with the GNSS fixes, they enter a reduced position--yaw--scale graph that places the backbone's local point maps in a geographic frame. On two dense urban recordings, the method reduced the ATE of the raw streaming reconstruction from 119.15 m to 8.18 m and from 379.48 m to 11.81 m (93.1\% and 96.9\%). A drifting local map thus becomes a georeferenced one over the full route. Within this system, the roadside anchors mainly corrected height and the error near the stations. They cut the vertical RMSE by up to 63\% and the error within 50 m of the stations by 60--74\%, and reduced the Chamfer distance of the placed dense map by 18--38\% relative to the graph without them. Future work will study denser or better-placed roadside stations and anchors that also constrain heading.
\FloatBarrier
\bibliographystyle{IEEEtran}
\bibliography{references}
\end{document}